\documentclass[lettersize,journal]{IEEEtran}
\usepackage{amsmath,amsfonts,amssymb}
\usepackage{graphicx}
\usepackage{url}

\usepackage{cite}
\usepackage{xcolor}
\usepackage{booktabs}
\usepackage{enumitem}

\begin{document}
\title{SURA: A Modular and Reconfigurable Architecture for Heterogeneous Surface and Underwater Robotic Systems}
\author{Salvador~López-Barajas, Inés~Perez-Edo, Mario~López-Honrubia, Raúl~Marín~Prades, and Pedro~J.~Sanz%
\thanks{S. López-Barajas, I. Perez-Edo, M. López-Honrubia, R. Marín Prades, and P. J. Sanz are with the IRS Lab (Interactive and Robotic Systems), Universitat Jaume I, 12071 Castellón de la Plana, Spain.}}
\markboth{}{}
\maketitle
\begin{abstract}
Marine robotic operations increasingly rely on heterogeneous teams composed of surface and underwater vehicles with different sensing, actuation, navigation, and intervention capabilities. However, integrating these platforms into a common operational framework remains challenging due to differences in hardware interfaces, control architectures, communication requirements, and mission-level functionalities. This paper presents SURA (Surface and Underwater Robot Architecture), an open-source, modular, and reconfigurable ROS 2-based architecture for the development and integration of heterogeneous marine robotic systems. SURA organizes the robotic software stack into reusable modules for hardware interfacing, perception, state estimation, control, mission execution, and system supervision, while allowing platform-specific components to be independently configured. A transversal safety and supervision framework monitors system health, communication, power, and operational constraints, enabling fault-aware mission execution and predefined safe behaviors. The architecture supports both surface and underwater platforms, ranging from survey-oriented autonomous surface vehicles to intervention-capable underwater robots equipped with robotic manipulators. Its modularity enables sensors, controllers, actuators, and mission capabilities to be added or exchanged without redesigning the complete robotic system. SURA is experimentally evaluated through multiple simulation and real-world marine robotic configurations involving autonomous surface navigation, bathymetric and underwater mapping, underwater vehicle control, and manipulation-oriented operations. The results demonstrate the capability of the proposed architecture to support heterogeneous platforms and mission requirements under a unified software framework, facilitating system reconfiguration, component reuse, and the deployment of increasingly complex cooperative marine robotic applications.
\end{abstract}
\section*{Note to Practitioners}
Marine robotic systems are commonly developed around specific vehicles and hardware configurations, making software reuse and system extension difficult when new sensors, actuators, or robotic platforms are introduced. SURA was developed as a modular ROS 2-based framework that can be used both with low cost commercially available marine robots and with newly developed custom platforms. The architecture provides reusable components covering the main functionalities required for robotic operation, including hardware interfacing, state estimation, mission execution with action-level guidance, and control at different levels, from actuator and force allocation to velocity- and position-based vehicle control. This modular organization allows practitioners to progressively integrate new sensing, actuation, manipulation, or autonomy capabilities without redesigning the complete software stack. Although SURA is platform-independent, dedicated integrations are provided for widely used platforms such as the BlueROV2 and BlueBoat, significantly reducing the effort required to deploy the architecture on existing hardware. The framework includes a comprehensive suite of simulations using the Stonefish simulator~\cite{stonefish}, together with extensive documentation covering installation, configuration, and integration. The SURA documentation is available online.\footnote{\url{https://sura-framework.readthedocs.io/en/latest/overview.html}} Developer examples guide practitioners in implementing their own autonomous actions and integrating custom sensors, while shared examples of marine application integrations provide reusable references for adapting SURA to new robotic systems and use cases. Consequently, SURA can be used either as a ready-to-deploy framework for supported commercial platforms or as a foundation for developing and integrating new surface and underwater robots. The architecture is particularly suited to research and field applications in which robotic configurations evolve over time and software components must be reused across heterogeneous platforms and missions.
\begin{IEEEkeywords}
Marine robotics, robot automation, heterogeneous robots, autonomous surface
vehicles, autonomous underwater vehicles, mission execution, system architecture.
\end{IEEEkeywords}
\section{Introduction}
\label{sec:introduction}

Marine robotic systems support environmental monitoring, hydrographic
surveying, infrastructure inspection, aquaculture, search and recovery, and
subsea intervention. These applications increasingly involve heterogeneous
combinations of unmanned surface vehicles (USVs), including autonomous surface vehicles (ASVs), autonomous underwater
vehicles (AUVs), remotely operated vehicles (ROVs), and intervention AUVs
(AVMS) equipped with one or more manipulators~\cite{bae2023survey,sivcev2018underwater}.
Combining these platforms extends sensing, navigation, communication, and
manipulation capabilities, but also exposes substantial differences in
actuation, navigation, communication links, computational resources, and levels
of autonomy. Software architecture is therefore central to making heterogeneous
marine systems reliable, reusable, and practical to extend.

Marine robots are nevertheless commonly developed around a particular vehicle,
sensor suite, actuator layout, and mission. Introducing a new sensor, replacing
a controller, or transferring an autonomy capability to another platform can
then require changes across several tightly coupled subsystems. This limitation
is especially significant for research systems, whose hardware and operational
roles evolve throughout their lifetime. Modularity, hardware abstraction, and
stable interfaces can reduce the resulting integration and validation effort.
ROS~2 provides a suitable middleware foundation through its modular and
distributed communication model~\cite{macenski2022ros2}, but middleware alone
does not prescribe how vehicle functions should be organized or reused across
different marine platforms.

Prior work addresses complementary parts of this problem. Mission-oriented
frameworks structure autonomous decision making; onboard toolchains connect
navigation, control, and vehicle services; intervention architectures coordinate
vehicle and manipulator functions; and fleet infrastructures support
multi-vehicle command, communication, and data management
~\cite{benjamin2010moos,pinto2012lsts,harris2020oceanids,palmer2024angler}.
These frameworks cover different parts of the marine robotic software stack, with varying support for surface, underwater, and intervention platforms. Section~\ref{sec:related} reviews their scope in relation to SURA.

This paper presents \emph{SURA} (\emph{Surface and Underwater Robot
Architecture}), a modular and reconfigurable ROS~2-based architecture for ASVs,
AUVs, and AVMS. SURA separates reusable functionality from platform-specific
integration through explicit interfaces and configuration. Its ROS~2/DDS
communication model allows sensing, estimation, control, mission, supervision,
and operator components to execute on different onboard or topside computers
connected to the same network while preserving their logical interfaces. The
architecture also incorporates operational-safety supervision and autonomous
responses, including returning toward a configured safe region or commanding an
underwater vehicle to surface when applicable. AVMS integration is supported
through vehicle--manipulator interfaces and task-priority control. This article outlines the controller and explains its integration into SURA; experimental validation is outside its scope and will be presented in future work.

The contributions of this work are threefold: 1) a common ROS~2 architecture
that organizes reusable and platform-specific functionality for ASVs, AUVs, and
AVMS; 2) a configuration and deployment approach that supports distributed
execution, component replacement, and operational-safety behaviors without
changing the upper-level interfaces; and 3) a multiplatform evaluation using
real surface and underwater robots to assess reuse, reconfiguration, autonomous
execution, and system observability, together with an AVMS task-priority
integration whose detailed validation is reserved for future publication. The
remainder of the paper reviews related architectures, derives the design
requirements, presents the SURA organization and platform integrations, and
reports the experimental evaluation and conclusions.

\section{Related Work}
\label{sec:related}
The integration problem defined in Section~\ref{sec:introduction} has been
approached at different architectural levels. This section reviews the principal
contributions in marine autonomy, onboard integration, intervention, and fleet
operation, and then compares their documented functional and platform scope.

\subsection{Marine Autonomy and Onboard Architectures}
MOOS-IvP separates behavior-based autonomy from vehicle navigation and control
through a publish--subscribe database and the backseat-driver paradigm, enabling
mission behaviors to be reused across surface and underwater
vehicles~\cite{benjamin2010moos}. T-REX emphasizes onboard deliberation,
temporal planning, and execution under changing ocean
conditions~\cite{mcgann2008trex}. Their principal contribution lies in
mission-level autonomy and the composition of executable behaviors.

Broader onboard stacks connect autonomy with vehicle services. COLA2 combines
reactive control, execution, navigation, and mission layers in a
component-oriented AUV architecture~\cite{palomeras2012cola2}. The LSTS
toolchain joins DUNE onboard services, the IMC communication protocol, and
Neptus mission planning, supervision, and data analysis for networked surface
and underwater vehicles~\cite{pinto2012lsts}. ArduSub follows an
autopilot-centered approach that integrates state estimation, stabilization,
depth and position modes, mission execution, and configurable failsafes for
submersible vehicles~\cite{ardusubdocs}. These systems range from focused
autonomy executives to complete toolchains and deployable low-level autopilots.

\subsection{Intervention and Cooperative Robotic Frameworks}
Intervention adds the requirement to coordinate vehicle motion, manipulation,
perception, and task execution. SAUVIM introduced a sensor-data-bus architecture
for an AVMS with distributed processors, redundant sensing, and a robotic
manipulator~\cite{kim2004sauvim}. TRIDENT combined a cooperative surface craft
and an AVMS, separating survey and manipulation stages while coordinating
information and services~\cite{sanz2010trident}. MARIS focused on distributed
whole-body and cooperative control for AVMS systems
~\cite{simetti2015maris}, whereas Angler provided ROS~2 autonomy components and
hardware-independent interfaces for lightweight AVMS
~\cite{palmer2024angler}. These works differ in whether their primary
contribution is a dedicated intervention platform, a cooperative mission
concept, a control framework, or a reusable autonomy architecture.

\subsection{Fleet-Level and Distributed Marine Systems}
Multi-vehicle systems emphasize interoperable communication, shared information,
and supervision above the individual vehicle. SWARMs targets cooperative meshes
of heterogeneous marine robots through a modular onboard architecture, semantic
information models, and distributed mission execution
~\cite{realarce2016swarms}. Oceanids C2 provides command, control, data
management, and over-the-horizon operation for heterogeneous fleets through
modular services and distributed infrastructure~\cite{harris2020oceanids}.
Their fleet-level coordination role is distinct from distributing the software
functions of one vehicle across several networked computers.

\subsection{Comparative Analysis and Positioning of SURA}
Table~\ref{tab:architecture_comparison} summarizes the functional coverage, supported platforms, and implementation characteristics of different marine robotic architectures. Entries are based on the cited publications and project documentation~\cite{moosivpsoftware,trexsoftware,cola2software,lstssoftware,ardupilotsoftware,anglersoftware}.

\begin{table*}[!t]
\caption{Functional coverage and implementation characteristics of different marine robotic architectures.}
\label{tab:architecture_comparison}
\centering
\scriptsize
\setlength{\tabcolsep}{2.0pt}
\renewcommand{\arraystretch}{1.12}
\resizebox{\textwidth}{!}{%
\begin{tabular}{p{0.105\textwidth}p{0.125\textwidth}p{0.095\textwidth}*{12}{c}}
\toprule
\textbf{Architecture} & \textbf{Integration substrate} & \textbf{Platforms} &
\rotatebox{60}{\textbf{Perception}} &
\rotatebox{60}{\textbf{State estimation}} &
\rotatebox{60}{\textbf{Control}} &
\rotatebox{60}{\textbf{Mission autonomy}} &
\rotatebox{60}{\textbf{Intervention}} &
\rotatebox{60}{\textbf{Distributed execution}} &
\rotatebox{60}{\textbf{Multi-robot / fleet}} &
\rotatebox{60}{\textbf{Safety}} &
\rotatebox{60}{\textbf{Open source}} &
\rotatebox{60}{\textbf{Modular}} &
\rotatebox{60}{\textbf{Reconfigurable}} &
\rotatebox{60}{\textbf{Deployment support}} \\
\midrule
MOOS-IvP & MOOSDB & ASV, AUV &
$\circ$ & $\circ$ & $\circ$ & $\checkmark$ & -- & $\checkmark$ & $\checkmark$ & $\circ$ & $\checkmark$ & $\checkmark$ & $\checkmark$ & $\checkmark$ \\
T-REX & Deliberative executive & AUV &
$\circ$ & $\circ$ & $\circ$ & $\checkmark$ & -- & $\circ$ & -- & -- & $\circ$ & $\checkmark$ & $\circ$ & $\circ$ \\
COLA2 & Components / ROS & AUV &
$\circ$ & $\checkmark$ & $\checkmark$ & $\checkmark$ & $\circ$ & $\circ$ & $\circ$ & $\checkmark$ & -- & $\checkmark$ & $\circ$ & $\circ$ \\
LSTS & DUNE / IMC / Neptus & ASV, AUV, ROV &
$\checkmark$ & $\checkmark$ & $\checkmark$ & $\checkmark$ & $\circ$ & $\checkmark$ & $\checkmark$ & $\circ$ & $\checkmark$ & $\checkmark$ & $\checkmark$ & $\checkmark$ \\
ArduSub & ArduPilot / MAVLink & ROV, AUV &
$\circ$ & $\checkmark$ & $\checkmark$ & $\checkmark$ & $\circ$ & $\circ$ & -- & $\checkmark$ & $\checkmark$ & $\circ$ & $\checkmark$ & $\checkmark$ \\
SAUVIM & Sensor data bus & AVMS &
$\checkmark$ & $\checkmark$ & $\checkmark$ & $\checkmark$ & $\checkmark$ & $\checkmark$ & -- & $\checkmark$ &  & $\checkmark$ & $\checkmark$ & -- \\
TRIDENT & Service-oriented & ASV, AVMS &
$\checkmark$ & $\checkmark$ & $\checkmark$ & $\checkmark$ & $\checkmark$ & $\checkmark$ & $\checkmark$ & $\circ$ &  & $\checkmark$ & $\circ$ & -- \\
MARIS & Distributed control & AVMS &
$\circ$ & $\circ$ & $\checkmark$ & $\circ$ & $\checkmark$ & $\checkmark$ & $\checkmark$ & $\circ$ &  & $\circ$ &  & -- \\
SWARMs & ROS / semantic models & ASV, AUV, ROV &
$\circ$ & $\circ$ & $\circ$ & $\checkmark$ & $\circ$ & $\checkmark$ & $\checkmark$ & $\circ$ &  & $\checkmark$ & $\circ$ & $\circ$ \\
Oceanids C2 & Web services / messaging & Heterogeneous fleet &
$\circ$ & $\circ$ & -- & $\checkmark$ & -- & $\checkmark$ & $\checkmark$ & $\checkmark$ &  & $\checkmark$ & $\checkmark$ & $\checkmark$ \\
Angler & ROS~2 / DDS & Lightweight AVMS &
$\circ$ & $\checkmark$ & $\checkmark$ & $\checkmark$ & $\checkmark$ & $\checkmark$ & -- & $\circ$ & $\checkmark$ & $\checkmark$ & $\checkmark$ & $\checkmark$ \\
\textbf{SURA} & \textbf{ROS~2 / DDS} & \textbf{ASV, AUV, AVMS} &
$\checkmark$ & $\checkmark$ & $\checkmark$ & $\checkmark$ & $\checkmark$ & $\checkmark$ & $\checkmark$ & $\checkmark$ & $\checkmark$ & $\checkmark$ & $\checkmark$ & $\checkmark$ \\
\bottomrule
\end{tabular}
}

\vspace{2pt}
\parbox{0.98\textwidth}{\footnotesize
$\checkmark$: covered; $\circ$: partial or optional coverage; --: outside the documented scope or unavailable; blank: unspecified in the reviewed sources.}
\end{table*}

The comparison separates four complementary emphases. MOOS-IvP and T-REX
provide strong mission-execution concepts; COLA2, LSTS, and ArduSub cover larger
parts of the onboard vehicle chain; SAUVIM, TRIDENT, MARIS, and Angler establish
the principal intervention precedents; and SWARMs and Oceanids C2 focus on
multi-robot or fleet-level operation. Blank cells indicate unspecified information in the reviewed sources.

SURA is positioned as a vehicle-side architecture spanning these otherwise
separate concerns through a common set of interfaces and configurations. Its
distributed execution capability, described in Section~\ref{sec:introduction},
allows computation to be allocated across networked machines. SURA supports multi-robot operation and intervention through common interfaces and vehicle--manipulator control. The task-priority controller and its architectural integration are outlined here, while experimental intervention validation is reserved for future work.

These comparisons guide the requirements in the next section: SURA should support the main robot functions, allow hardware-specific modules to be replaced, make system behavior easy to monitor, provide clear responses to faults, and be straightforward to deploy.

\section{Design Requirements}
\label{sec:requirements}
SURA was designed to support the progressive development and deployment of heterogeneous marine robotic systems whose hardware configuration, sensing capabilities, control requirements, and mission objectives may evolve over time. Rather than targeting a specific vehicle, the architecture was defined according to the following system-level requirements.

\textbf{R1) Platform independence and heterogeneity:}
SURA shall support substantially different marine robotic platforms, including ASVs, AUVs/ROVs, and intervention-capable underwater systems. The architecture shall be applicable both to commercial platforms and to newly developed robots, isolating platform-specific hardware through common interfaces.

\textbf{R2) Modularity, reconfigurability, and extensibility:}
Perception, state estimation, control, mission execution, safety, communication, and hardware interfacing shall use replaceable components and explicit interfaces. Sensors, actuators, manipulators, controllers, and autonomy modules shall be added or exchanged without requiring redesign of the complete software stack.

\textbf{R3) Distributed and standardized communication:}
SURA shall support components distributed across onboard and topside computers while preserving common logical interfaces. ROS~2 publish--subscribe, service, and action mechanisms shall provide standardized exchange of measurements, commands, feedback, and diagnostics, while critical onboard functions shall remain operational without continuous dependence on a ground station.

\textbf{R4) Flexible perception and state estimation:}
The architecture shall support heterogeneous sensing configurations without assuming a fixed navigation or perception suite. Different combinations of IMU, GPS, DVL, pressure, altimeters, cameras, sonars, point clouds, and environmental sensors shall be integrable according to the platform and mission requirements.

\textbf{R5) Multi-level and replaceable control:}
The control architecture shall support different abstraction levels, from actuator commands and force or wrench allocation to velocity, position, and trajectory control. Individual control modules shall be independently replaceable while maintaining consistent interfaces between levels and allowing vehicle and manipulator control to coexist within the same architecture.

\textbf{R6) Mission abstraction and intervention extensibility:}
Mission-level components shall operate through reusable actions and capabilities rather than direct dependencies on platform-specific hardware. The same architecture shall support navigation, survey, mapping, inspection, and progressively more complex intervention tasks, including configurations equipped with robotic manipulators or multiple degrees of freedom.

\textbf{R7) Safety, supervision, and observability:}
Safety shall be treated as a transversal architectural requirement. SURA shall monitor component health, communication status, sensor availability, power conditions, controller operation, and relevant operational constraints, while providing system states, feedback, diagnostics, and logging for online supervision and post-mission analysis. Faults shall be able to trigger appropriate degraded or safe behaviors according to the platform and mission.

\textbf{R8) Multi-robot readiness and reproducible deployment:}
SURA-based vehicles shall expose common state, command, mission, and diagnostic interfaces that facilitate integration into heterogeneous multi-robot systems and higher-level fleet-management frameworks. At the same time, documented installation procedures, configuration files, launch descriptions, reference integrations, and deployment workflows shall reduce the effort required to reproduce the architecture across different computers and robotic platforms.

These requirements define the architectural boundaries of SURA. The architecture does not prescribe a particular perception algorithm, estimator, planner, or controller; instead, it defines how such components are organized, interconnected, supervised, and replaced so that a common software structure can be reused across heterogeneous marine robotic systems.

\section{SURA Architecture}
\label{sec:architecture}
\begin{figure*}[!t]
\centering
\includegraphics[width=\textwidth]{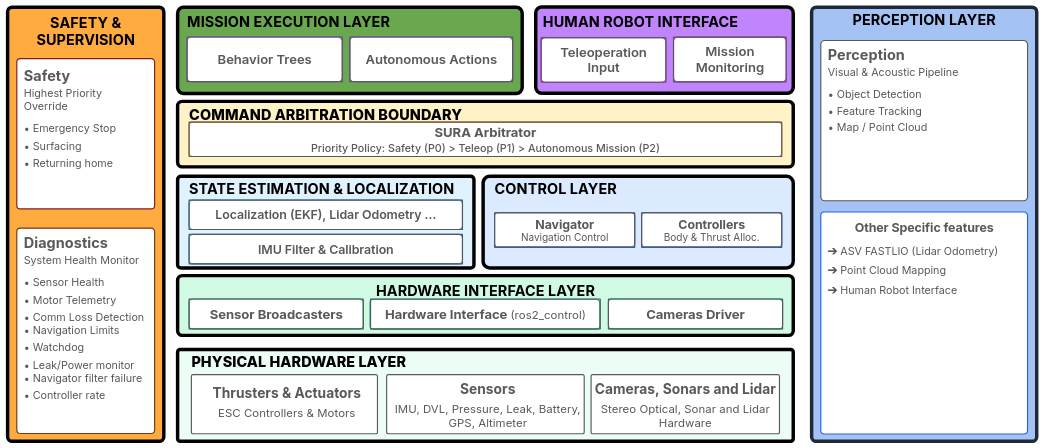}
\caption{Functional organization of the SURA architecture. Reusable ROS~2 components are organized into mission execution, command arbitration, state estimation, control, hardware interfacing, perception, and transversal safety and supervision functions.}
\label{fig:architecture}
\end{figure*}

Figure~\ref{fig:architecture} presents the functional organization of SURA. Rather than defining a rigid processing pipeline, SURA organizes the robotic system into loosely coupled functional blocks with well-defined ROS~2 interfaces. The architecture separates mission execution, command arbitration, state estimation, control, hardware interfacing, perception, and physical devices, while safety and system supervision operate transversally across these functions. This organization allows the same architectural structure to be instantiated on platforms with different sensing, actuation, computational, and autonomy capabilities.

At the highest level, the \emph{Mission Execution Layer} contains the components responsible for generating high-level robot commands. Commands originate from autonomous missions, reusable actions, or teleoperation. Path-following actions read a supplied path and directly compute velocity references using line-of-sight (LOS) guidance, passing them through command arbitration to the vehicle controllers. A planning module and an obstacle avoidance module can be integrated when needed to support path generation and execution.

A central element of SURA is the \emph{Command Arbitration Boundary}. Multiple components may be capable of generating vehicle references simultaneously; direct access from all command sources to the controllers could otherwise result in conflicting commands. The arbitrator establishes a unique command authority according to a predefined priority policy. Safety behaviors have the highest authority, followed by operator teleoperation and autonomous mission commands. This mechanism provides controlled transitions between operating modes and enables safety-related behaviors to override nominal commands when required. Command arbitration is kept separate from the control algorithms so that controllers and command-generating components can evolve independently.

The \emph{State Estimation and Localization} subsystem provides a common vehicle state to the remaining architecture. Navigation measurements generated by the hardware and sensor interfaces are processed through calibration and filtering components before being fused by the localization estimator. Consequently, the navigation sensor suite can vary among platforms while preserving a consistent state representation for control and autonomous operation. This block provides the estimated state used throughout SURA. Another filter can be easily implemented or substituted through the same interfaces.

The \emph{Control Layer} transforms the active references selected by the arbitrator into commands suitable for the vehicle actuation system. SURA supports control at different abstraction levels, enabling references to be expressed as position, velocity, body forces or moments, and ultimately individual actuator commands. Vehicle navigation control and lower-level body and thrust allocation are thus separated into reusable components. This multi-level organization permits controllers to be replaced or adapted to the kinematic and dynamic characteristics of each platform without modifying the mission-level interfaces.

\begin{figure*}[!t]
\centering
\includegraphics[width=\textwidth]{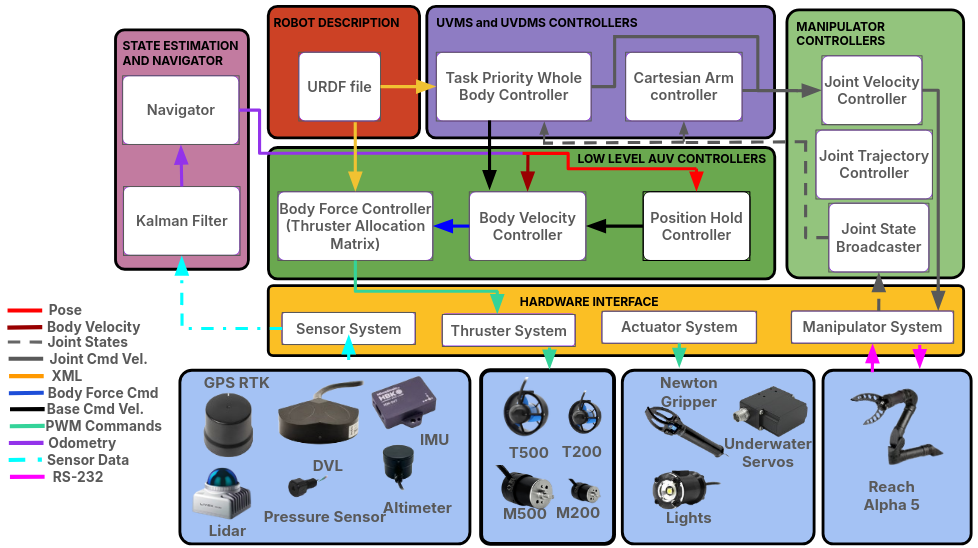}
\caption{Low-level control and hardware interfaces in SURA. Vehicle position, velocity, and force allocation form a cascade connected to the thrusters through the hardware interface layer. Sensor feedback reaches the controllers through state estimation and the Navigator, while manipulator and auxiliary actuator interfaces support intervention and autonomous actions.}
\label{fig:controllers}
\end{figure*}

Figure~\ref{fig:controllers} details the control and hardware interfaces. Sensor broadcasters publish measurements from \emph{ros2\_control} state interfaces; filtered odometry reaches the controllers through the Navigator, which provides position, orientation, velocity, and altitude feedback.

Position Hold generates velocity references for Body Velocity, whose PID loops produce a body-frame wrench. Body Force allocates this wrench among the thrusters using their mounting geometry, and the hardware interface converts the resulting thrust commands into actuator signals. AUV and AVMS configurations also include chainable Stabilize and Depth Hold controllers. Stabilize regulates attitude; Depth Hold adds depth regulation. In a common configuration, Body Velocity passes its wrench to Depth Hold, which applies attitude and depth corrections before forwarding it to Body Force for thruster allocation.

For AVMS, the Task Priority Whole Body Controller supplies vehicle velocity references to this cascade and joint velocity references to the manipulator controllers. Joint feedback and commands pass through the Manipulator System hardware interface; the Alpha arm uses a dedicated \emph{SystemInterface} with serial communication. Cartesian Arm and Joint Trajectory controllers support independent arm commands and action-generated trajectories, while the auxiliary Actuator System handles devices such as grippers, servos, and lights.

The \emph{Hardware Interface Layer} encapsulates platform-dependent interaction with physical devices. Sensor broadcasters convert measurements from navigation and payload sensors into standardized ROS~2 representations, whereas the vehicle hardware interface connects control commands to the physical actuation system. This boundary isolates platform-specific drivers and communication protocols from reusable estimation, control, and autonomy modules. The URDF declares all sensors and actuators, including thruster positions and orientations. Updating this description allows the hardware configuration to change without modifying higher-level components.

The \emph{Perception Layer} is maintained independently from the core navigation and control chain. Camera, sonar, LiDAR, and other payload drivers expose sensor information to application-specific modules for object detection, visual or acoustic processing, odometry, point-cloud generation, mapping, and human--robot interaction. This separation allows perception capabilities to be added according to mission requirements without introducing dependencies into safety-critical low-level control components.

Finally, \emph{Safety and Supervision} constitute transversal functions across the complete architecture. Diagnostic components monitor sensor health, motor telemetry, communication losses, navigation limits, watchdogs, power and leak conditions, estimator failures, and controller execution. Detected events are propagated to the safety component, which can request an appropriate response through the command-arbitration mechanism. Depending on the event and platform, these responses include command inhibition, emergency stop, surfacing, return-to-home behavior, or transition to another predefined safe state. This organization keeps safety monitoring independent from individual controllers while providing it with higher command authority when required.

The blocks in Fig.~\ref{fig:architecture} represent logical functional boundaries rather than a fixed allocation to individual computers. ROS~2 allows them to be distributed across onboard computers, the ground control station (GCS), and other networked systems while preserving their logical interfaces. Onboard and topside components exchange state, commands, feedback, and diagnostics through the same ROS~2 interfaces.
\section{Integration of Heterogeneous Platforms}
\label{sec:integration}
\begin{figure*}[!t]
\centering
\includegraphics[width=\textwidth]{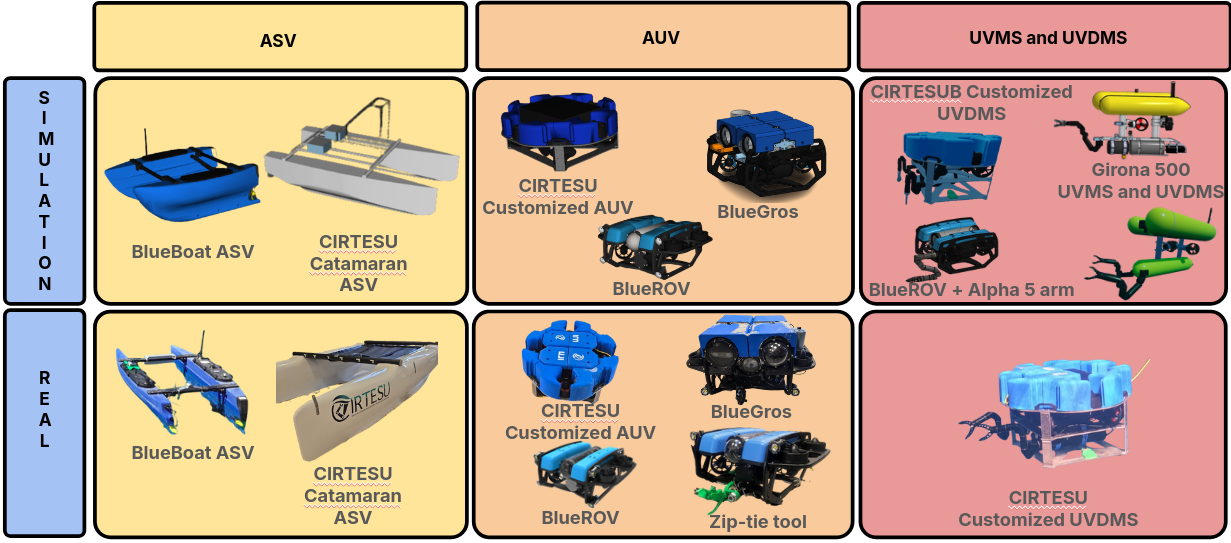}
\caption{SURA platforms in simulation (top) and hardware (bottom).}
\label{fig:sura_robots}
\end{figure*}

Figure~\ref{fig:sura_robots} summarizes SURA platforms in simulation and hardware.
\begin{table*}[!t]
\caption{SURA Instantiation Across Platforms\label{tab:platforms}}
\centering\footnotesize
\setlength{\tabcolsep}{5pt}
\begin{tabular}{p{0.17\textwidth}p{0.25\textwidth}p{0.25\textwidth}p{0.24\textwidth}}
\toprule
\textbf{Layer} & \textbf{BlueBoat ASV} & \textbf{BlueGros AUV} & \textbf{AVDMS extension}\\
\midrule
Mission/actions & Follow-path, go-to-pose, station keeping, return-to-home & Follow-path, surface, go-to-depth, go-to-pose & Grasp object, release object\\
State/guidance & GPS/IMU and Fast-LIO navigation; survey path & DVL, pressure, IMU, visual markers & AUV state + arm joint state\\
Control & Body velocity, body force, position hold & Body velocity, body force, depth hold, stabilize & AUV controllers + Task Priority Controller, Joint Trajectory Controller, Cartesian Arm Controller, Joint Velocity Controller\\
Hardware & Thrusters, LiDAR, multibeam, Raspberry Pi 4, Jetson Orin Nano & Underwater thrusters, DVL, pressure, GPS, localization camera, ZED stereo camera, Raspberry Pi 4, Jetson Orin Nano & AUV hardware + manipulators + Raspberry Pi 5\\
\bottomrule
\end{tabular}
\end{table*}
SURA and the integrated sensors turn the BlueBoat USV into the BlueBoat ASV and the BlueROV2 into the BlueGros AUV by adding autonomous navigation and mission execution. Table~\ref{tab:platforms} summarizes their mission capabilities, state inputs, controllers, and hardware, together with the intervention extension.
\subsection{ASV Configuration}
\label{sec:asv_configuration}
The BlueBoat ASV is a differential-thrust autonomous surface vehicle whose propulsion system directly actuates only surge velocity along the body-frame $x$ axis and yaw angular velocity about the body-frame $z$ axis. Combined thrust produces forward motion, whereas differential thrust produces turning. Sway is not independently actuated, although environmental disturbances can induce lateral motion.

\begin{figure}[!t]
\centering
\includegraphics[width=\columnwidth]{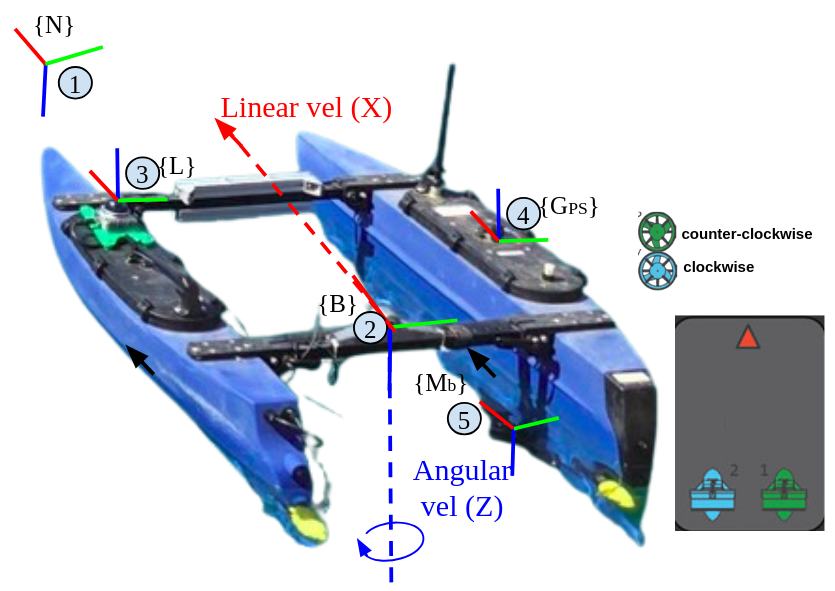}
\caption{BlueBoat configuration and reference frames: navigation (1), vehicle body (2), LiDAR (3), GPS (4), and multibeam (5). The longitudinal thrusters actuate surge and yaw.}
\label{fig:blueboat_frames}
\end{figure}

Figure~\ref{fig:blueboat_frames} shows the BlueBoat configuration. Fixed sensor-to-body transformations provide a common spatial reference for navigation, control, and mapping.

Let $\boldsymbol{\eta}=[x,y,\psi]^\mathsf{T}$ denote planar position and heading in $\{N\}$ and $\boldsymbol{\nu}=[u,r]^\mathsf{T}$ the body-frame surge velocity and yaw rate. Neglecting sway, heave, roll, and pitch in the simplified control model, the kinematics are
\begin{equation}
\dot{\boldsymbol{\eta}}=
\begin{bmatrix}\cos\psi&0\\\sin\psi&0\\0&1\end{bmatrix}
\boldsymbol{\nu}.
\label{eq:asv_kinematics}
\end{equation}
Thruster forces affect body velocities through the vehicle dynamics. Let $f_i$ denote the signed force of thruster $i$, positive along body $x$, and $y_i$ its signed lateral offset from the body origin. Neglecting cross-coupling and using linear damping yields
\begin{equation}
\begin{bmatrix}m_u&0\\0&I_r\end{bmatrix}\dot{\boldsymbol{\nu}}+
\begin{bmatrix}d_u&0\\0&d_r\end{bmatrix}\boldsymbol{\nu}=
\begin{bmatrix}1&1\\-y_1&-y_2\end{bmatrix}
\begin{bmatrix}f_1\\f_2\end{bmatrix},
\label{eq:asv_thruster_dynamics}
\end{equation}
where $m_u$ and $I_r$ are effective surge and yaw inertias, including added-mass effects, and $d_u,d_r>0$ are damping coefficients. For symmetric mounting, $y_1=-y_2$ and $|y_i|=b$: the surge force is $f_1+f_2$ and the yaw moment is $-y_1(f_1-f_2)$. At steady state,
\begin{equation}
u=\frac{f_1+f_2}{d_u},\qquad
r=\frac{-y_1f_1-y_2f_2}{d_r}.
\label{eq:asv_steady_velocity}
\end{equation}
These equations connect SURA's body-velocity and body-force control stages without assuming that applied force instantaneously determines velocity.

The sensing suite combines a Livox Mid-360 LiDAR and its integrated IMU, a GPS receiver, and a downward-looking Cerulean Sonar Surveyor 240-16 multibeam echosounder with 16 beams~\cite{surveyor24016}. GPS provides geographic anchoring for the map. FAST-LIO~\cite{fastlio,fastlio2} tightly couples LiDAR and inertial measurements through an iterated Kalman filter to estimate vehicle motion and build a local surface map; its interfaces were adapted to SURA. The bathymetric map is built by transforming successive multibeam returns into a common navigation frame using the fixed sensor mounting transformation and the estimated vehicle pose, then accumulating them along the trajectory.

\subsection{AUV Configuration}
\label{sec:auv_configuration}
\begin{figure}[!t]
\centering
\includegraphics[width=\columnwidth]{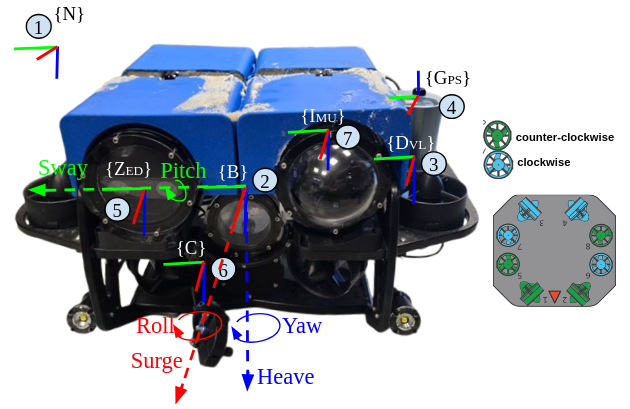}
\caption{BlueGros, the experimental BlueROV2 Heavy platform adapted for SURA. Numbered frames denote navigation/NED (1), vehicle body (2), DVL (3), GPS (4), ZED stereo camera (5), downward-looking camera (6), and IMU (7).}
\label{fig:bluerov_frames}
\end{figure}

The BlueGros AUV, shown in Fig.~\ref{fig:bluerov_frames}, is based on a BlueROV2 in Heavy Configuration~\cite{bluerov2heavy}, substantially adapted to the SURA architecture and the perception and localization requirements of the experiments. The vehicle incorporates two battery enclosures and two cylindrical electronics enclosures. One electronics enclosure houses the standard BlueROV electronics required for low-level vehicle operation; the second houses an NVIDIA Jetson Orin Nano and a ZED stereo camera. The Jetson provides additional onboard computational resources for the SURA software stack and perception processes, while the ZED camera generates three-dimensional environmental point clouds. The vehicle is integrated into and operated through SURA.

Navigation relies on a Cerulean Sonar DVL-75~\cite{dvl75}, an IMU, a pressure sensor, and a downward-looking camera observing ArUco markers on the tank floor. The DVL system includes a GPS receiver, which is not used for underwater localization in the tank. The ZED stereo camera provides point clouds for environmental perception.

Buoyancy and trim were adjusted to accommodate the added hardware for underwater operation. The Heavy configuration's vectored eight-thruster arrangement provides actuation in all six rigid-body degrees of freedom: surge, sway, heave, roll, pitch, and yaw~\cite{bluerov2heavy}. This maneuvering capability supports trajectory tracking and underwater inspection.

For the six-degree-of-freedom vehicle, let $\boldsymbol{\eta}\in\mathbb{R}^{6}$ denote position and orientation, and $\boldsymbol{\nu}\in\mathbb{R}^{6}$ the body-frame velocity. Its dynamics can be written as
\begin{equation}
\begin{split}
\mathbf{M}\dot{\boldsymbol{\nu}}+\mathbf{C}(\boldsymbol{\nu})\boldsymbol{\nu}
+\mathbf{D}(\boldsymbol{\nu})\boldsymbol{\nu}+\mathbf{g}(\boldsymbol{\eta})\\
=\mathbf{B}_T\mathbf{f}+\boldsymbol{\tau}_{\mathrm{ext}},
\end{split}
\label{eq:auv_dynamics}
\end{equation}
where $\mathbf{M}$ includes rigid-body and added-mass inertia, $\mathbf{C}$ and $\mathbf{D}$ describe Coriolis and hydrodynamic damping effects, $\mathbf{g}$ contains restoring forces and moments, and $\boldsymbol{\tau}_{\mathrm{ext}}$ denotes external disturbances. For the eight thrusters, with signed forces $\mathbf{f}=[f_1,\ldots,f_8]^{\mathsf T}$, thrust directions $\mathbf{d}_k$, and mounting positions $\mathbf{r}_k$, the allocation matrix is
\begin{equation}
\begin{aligned}
\boldsymbol{\tau}_B&=\mathbf{B}_T\mathbf{f},\\
\mathbf{B}_T&=
\begin{bmatrix}
\mathbf{d}_1&\cdots&\mathbf{d}_8\\
\mathbf{r}_1\times\mathbf{d}_1&\cdots&\mathbf{r}_8\times\mathbf{d}_8
\end{bmatrix}\in\mathbb{R}^{6\times8}.
\end{aligned}
\label{eq:auv_allocation}
\end{equation}
The nominal allocation neglects propeller reaction torques. In the unconstrained case, $\mathbf{f}_r=\mathbf{B}_T^{\dagger}\boldsymbol{\tau}_{B,r}$ gives a minimum-norm solution; actuator limits must also be respected. These equations describe the vehicle dynamics and allocation underlying SURA's reusable control stages, without implying full model-based compensation.

\subsection{Extension to Intervention Systems}
\label{sec:uvdms_configuration}
The customized AUV shown in Fig.~\ref{fig:sura_robots} was extended with an intervention payload that includes a watertight cylindrical enclosure containing a Raspberry Pi~5. This computer runs the manipulator hardware interface, arm controllers, and whole-body controller, while the vehicle components remain on the existing onboard computer. This deployment demonstrates SURA's support for distributed control through shared ROS~2 interfaces.

The CIRTESU-UVDMS, an autonomous vehicle dual-manipulator system (AVDMS), was developed entirely from scratch for autonomous underwater intervention. It adopts SURA's AUV controllers as its vehicle-control foundation and extends them with a task-priority Whole Body Controller that coordinates the floating base and both manipulators. This integration follows the vehicle--manipulator modeling and control principles described by Antonelli~\cite{antonelli2018underwater}. Mission execution, command arbitration, state estimation, and safety supervision retain their architectural roles, while the additional controller produces coordinated vehicle and joint velocity references.

\begin{figure}[!t]
\centering
\includegraphics[width=\columnwidth]{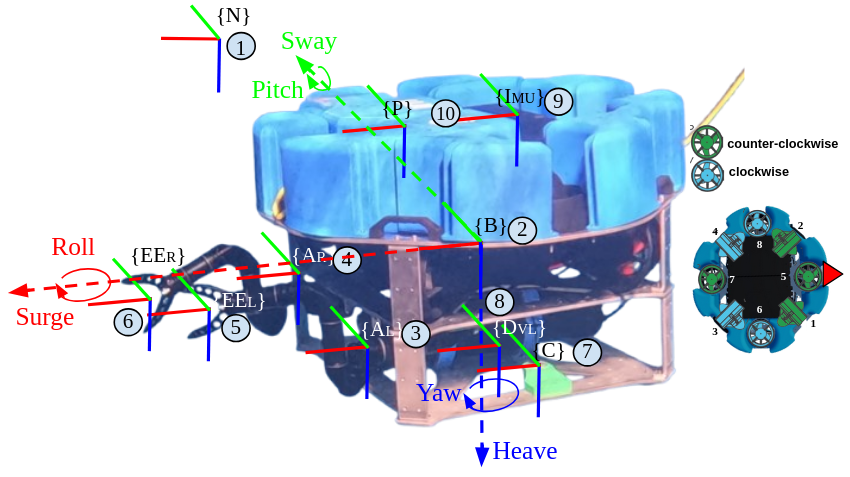}
\caption{CIRTESU-UVDMS and its reference frames: navigation (1), vehicle body (2), manipulator bases (3--4), end-effectors (5--6), downward-looking camera (7), DVL (8), IMU (9), and pressure sensor (10). The inset shows the vectored eight-thruster configuration and propeller rotation directions.}
\label{fig:uvdms_frames}
\end{figure}

The intervention platform in Fig.~\ref{fig:uvdms_frames} has an approximate mass of 50~kg and a characteristic size of approximately 70~cm. Its eight A50 thrusters~\cite{a50thruster} belong to the same class of underwater propulsion units as the Blue Robotics T500~\cite{t500thruster}. Their vectored configuration, visible in Fig.~\ref{fig:uvdms_frames}, enables the omnidirectional vehicle motion needed for precise intervention. Two Reach Alpha manipulators~\cite{reachalpha} provide four rotational degrees of freedom (DOF) each, excluding gripper opening and closing. Together with the six vehicle DOF, they form a redundant 14-DOF articulated system. Each individual vehicle--arm chain has 10 DOF available for positioning and orienting its end-effector. A detailed description of the mechatronics and mechanical design will be presented in a forthcoming publication. Fused navigation measurements and manipulator joint feedback provide the common state required for whole-body control.

Let $\boldsymbol{\eta}\in\mathbb{R}^{6}$ denote the vehicle position and Euler-angle orientation in $\{N\}$, $\boldsymbol{\nu}\in\mathbb{R}^{6}$ its body-frame linear and angular velocity, and $\mathbf{q}_a\in\mathbb{R}^{4}$ the joint coordinates of arm $a\in\{L,R\}$. The generalized configuration and velocity are
\begin{equation}
\begin{aligned}
\mathbf{q}&=[\boldsymbol{\eta}^{\mathsf T},\mathbf{q}_L^{\mathsf T},\mathbf{q}_R^{\mathsf T}]^{\mathsf T},\\
\mathbf{v}&=[\boldsymbol{\nu}^{\mathsf T},\dot{\mathbf{q}}_L^{\mathsf T},\dot{\mathbf{q}}_R^{\mathsf T}]^{\mathsf T},\\
\dot{\mathbf{q}}&=\operatorname{diag}(\mathbf{J}_{\eta}(\boldsymbol{\eta}),\mathbf{I}_4,\mathbf{I}_4)\mathbf{v},
\end{aligned}
\label{eq:uvdms_configuration}
\end{equation}
where $\mathbf{J}_{\eta}$ maps body velocity to navigation-frame position and Euler-angle rates, away from Euler-angle singularities. End-effector position and orientation follow from the transformation chain
\begin{equation}
{}^{N}\mathbf{T}_{EE_a}=
{}^{N}\mathbf{T}_{B}(\boldsymbol{\eta})\,
{}^{B}\mathbf{T}_{A_a}\,
{}^{A_a}\mathbf{T}_{EE_a}(\mathbf{q}_a),
\label{eq:uvdms_forward_kinematics}
\end{equation}
with fixed arm-to-body mounting transformations. Differentiation gives the end-effector twist, expressed in $\{N\}$,
\begin{equation}
\begin{aligned}
{}^{N}\boldsymbol{\mathcal V}_{EE_L}
&=[\mathbf{J}_{B,L}\ \mathbf{J}_{q,L}\ \mathbf{0}_{6\times4}]\mathbf{v},\\
{}^{N}\boldsymbol{\mathcal V}_{EE_R}
&=[\mathbf{J}_{B,R}\ \mathbf{0}_{6\times4}\ \mathbf{J}_{q,R}]\mathbf{v},
\end{aligned}
\label{eq:uvdms_velocity_kinematics}
\end{equation}
where $\mathbf{J}_{B,a}\in\mathbb{R}^{6\times6}$ includes vehicle motion and the end-effector offset, and $\mathbf{J}_{q,a}\in\mathbb{R}^{6\times4}$ is the arm Jacobian transformed into the same frame. Thus, either end-effector depends directly on the six vehicle velocities and its own four joint velocities, while both tasks share the floating base.

\subsubsection{Whole-Body Task-Priority Algorithm}
For a task variable $\boldsymbol{\sigma}_i(\mathbf{q})$, the task Jacobian satisfies $\dot{\boldsymbol{\sigma}}_i=\mathbf{J}_i\mathbf{v}$. A position or pose tracking objective supplies a reference rate $\mathbf{b}_i=\dot{\boldsymbol{\sigma}}_{i,d}+\mathbf{K}_i\mathbf{e}_i$, with positive feedback gains and a task error $\mathbf{e}_i$ consistent with the selected position and orientation representation. An ideal equality-task hierarchy can be summarized as
\begin{equation}
\begin{aligned}
\mathbf{v}_0&=\mathbf{0},\qquad \mathbf{P}_0=\mathbf{I}_{14},\\
\mathbf{v}_i&=\mathbf{v}_{i-1}
+(\mathbf{J}_i\mathbf{P}_{i-1})^{\dagger}
(\mathbf{b}_i-\mathbf{J}_i\mathbf{v}_{i-1}),\\
\mathbf{P}_i&=\mathbf{I}_{14}
-\mathbf{J}_{1:i}^{\dagger}\mathbf{J}_{1:i},
\end{aligned}
\label{eq:uvdms_task_priority}
\end{equation}
where $\dagger$ denotes the Moore--Penrose pseudoinverse and $\mathbf{J}_{1:i}$ stacks the Jacobians of tasks 1 through $i$, ordered from highest to lowest priority. Each correction lies in the null space of the higher-priority tasks, so lower-priority objectives use only the remaining motion freedom. Compatible end-effector tracking, vehicle attitude, and posture objectives can therefore be coordinated; joint-limit avoidance requires activation of the corresponding constraint tasks. Equation~\eqref{eq:uvdms_task_priority} summarizes the kinematic principle rather than the full treatment of task activation, singularities, and actuator limits.

The task-priority controller outputs vehicle and joint velocity references, which are executed by the corresponding SURA control chains. Further details of the kinematic analysis and control formulation are given in~\cite{uvdms_kinematic_details,uvdms_control_details}. SURA was tested on simulated Girona 500 UVMS/UVDMS (Fig.~\ref{fig:sura_robots}); experimental manipulation validation is future work.
\section{Experimental Validation}
\label{sec:experiments}
The evaluation assesses autonomous mission execution, navigation, controller execution times, and supervision during harbor surveying and cooperative surface and underwater tank operations. The ASV and AUV experiments evaluate complementary autonomous behaviors.
\subsection{Harbor Survey With the BlueBoat}
\label{sec:harbor}

\begin{figure*}[!t]
\centering
\includegraphics[width=\textwidth]{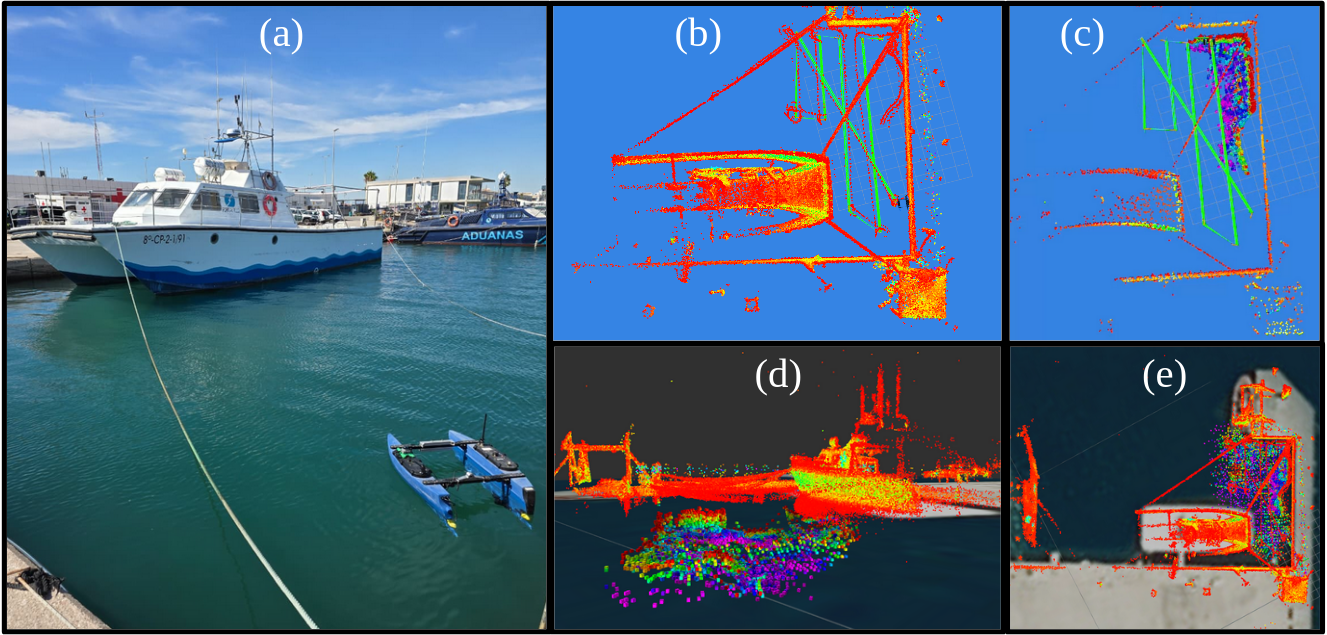}
\caption{Autonomous bathymetric survey in the Port of Castellón. (a) Experimental setup with the BlueBoat during field deployment. (b)--(c) The surface robot executing the survey trajectory. (d)--(e) Georeferenced bathymetric products overlaid on an aerial basemap, showing the mapped harbor area and seabed relief.}
\label{fig:harbor}
\end{figure*}

The field experiment validates the surface-vehicle instantiation of SURA in a
real harbor setting. The BlueBoat autonomously executes the planned survey
trajectory while acquiring multibeam observations. These observations are
registered with the vehicle state to produce a georeferenced bathymetric map of
the surveyed Port of Castellón area. Figure~\ref{fig:harbor} documents the
field setup, representative portions of the trajectory, and the resulting map
shown over an aerial basemap. A video of the bathymetric survey is available online.\footnote{\url{https://www.youtube.com/watch?v=J6yfyG8A-6Y}}

\begin{figure*}[!t]
\centering
\includegraphics[width=\textwidth]{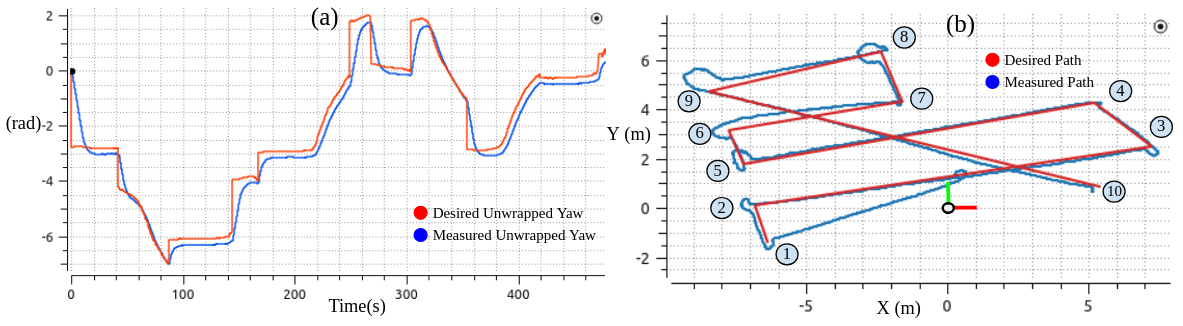}
\caption{BlueBoat autonomous path-following results: (a) desired and measured unwrapped yaw; and (b) desired and measured paths with ten target points in the map frame.}
\label{fig:asv_results}
\end{figure*}

Figure~\ref{fig:asv_results} presents the autonomous path-following results.
The planned path comprises ten target
points, each specifying a position and a target yaw. For presentation, the
desired and measured paths in Fig.~\ref{fig:asv_results}(b) are expressed in
the local map frame rather than the global frame. The measured path follows
the planned route with small lateral deviations between target points. These
deviations are consistent with disturbances such as currents or wind acting
in sway, along the body-frame $y$ axis, which the differential-thrust BlueBoat
cannot actuate directly.

The curved motions around some target points arise from the prescribed
waypoint orientation differing from the heading needed to proceed toward the
next waypoint. Specifying an orientation at a target point allows the sensing
direction to be controlled locally, adjusting the multibeam or LiDAR viewing direction at each target. Accordingly, the desired yaw changes both
to orient the vehicle toward the next target during transit and to attain
the prescribed yaw at that target. Figure~\ref{fig:asv_results}(a) compares
the desired and measured unwrapped yaw, showing heading tracking throughout
these transitions without discontinuities at angle wrap boundaries.

Position tracking is quantified by the distance between the estimated vehicle position $\mathbf{p}(t)$ and the reference or closest path point $\mathbf{p}_d(t)$,
\begin{equation}
e_p(t)=\left\|\mathbf{p}_d(t)-\mathbf{p}(t)\right\|_2.
\label{eq:position_error}
\end{equation}
For the ASV survey, cross-track error is the lateral deviation from the active path segment, whereas heading error is the wrapped difference between estimated and commanded yaw. The autonomous survey trajectory was completed successfully in 477.47~s. Table~\ref{tab:harbor_tracking} summarizes tracking performance during transit: the cross-track RMSE was 0.289~m, with a 95th-percentile absolute error of 0.693~m and a maximum of 0.975~m. The heading RMSE was $28.88^{\circ}$, including transients during changes in guidance direction and waypoint approach. At the final target, the position and heading errors were 0.299~m and $4.12^{\circ}$, respectively. These errors are evaluated relative to the estimated vehicle state. The sum of distances between consecutive targets is 61.80~m, compared with 72.48~m of estimated ASV travel from arrival at the first target to the last, sampled at 1~Hz.
\begin{table}[!t]
\caption{BlueBoat tracking performance during the autonomous harbor survey.}
\label{tab:harbor_tracking}
\centering\footnotesize
\begin{tabular}{lr}
\toprule
\textbf{Metric} & \textbf{Value}\\
\midrule
Mission duration (s) & 477.47\\
Reference path length (m) & 61.80\\
Estimated traveled distance (m) & 72.48\\
Cross-track RMSE (m) & 0.289\\
Absolute cross-track p95 / max (m) & 0.693 / 0.975\\
Heading RMSE ($^{\circ}$) & 28.88\\
Absolute heading p95 / max ($^{\circ}$) & 75.19 / 170.88\\
\bottomrule
\end{tabular}
\end{table}

\subsection{Cooperative Tank Experiment}
\label{sec:tank}

\begin{figure*}[!t]
\centering
\includegraphics[width=\textwidth]{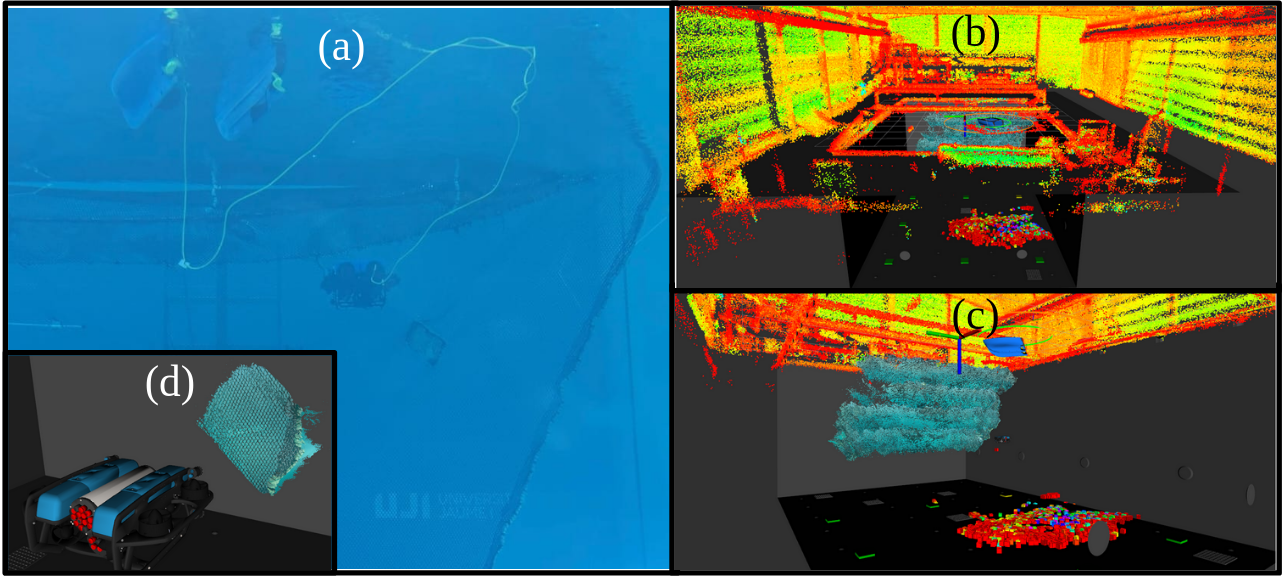}
\caption{Autonomous inspection of a submerged net segment in the tank. (a) BlueBoat and BlueGros experimental setup. (b) Surface map of the tank environment. (c) Stereo map of the submerged planar net generated by the BlueGros during the inspection. (d) ZED stereo point cloud at one instant of the underwater mission.}
\label{fig:tank}
\end{figure*}

This experiment validates the simultaneous use of the architecture on the two
vehicles. The BlueGros receives an autonomous trajectory to inspect a planar
segment of a submerged fish farm net while its ZED stereo camera produces a local 3-D map.
At the same time, the BlueBoat performs position holding around a desired
surface target. This complementary behavior is intended to keep the ASV within
a suitable operating region relative to the underwater vehicle, avoiding
unfavorable tether configurations that could constrain the BlueGros trajectory.
The experiment evaluates this regional position-hold behavior rather than
active tether control. As illustrated in Figure~\ref{fig:tank}, the experiment
includes both vehicles, the surface map, the reconstructed net map, and an
instantaneous underwater stereo point cloud. A video of the aquaculture net inspection experiment is available online.\footnote{\url{https://www.youtube.com/watch?v=jpdxoCo5eks}}

\subsubsection{Coordinated Trajectory and Position-Hold Results}
\begin{figure*}[!t]
\centering
\includegraphics[width=\textwidth]{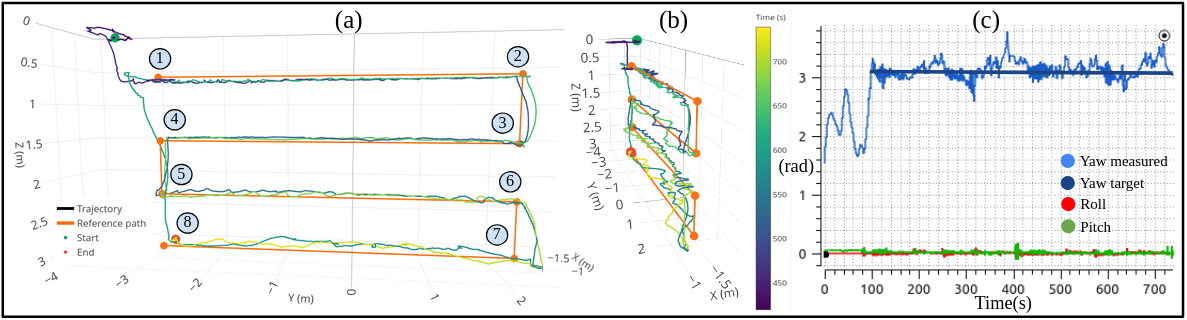}
\caption{Experimental path-following results for the BlueGros platform over two executions of the same desired trajectory: (a) complete reference path and measured trajectories with eight target points numbered 1--8; (b) oblique three-dimensional view of the trajectories relative to the target points, with color indicating time; and (c) vehicle orientation (roll, pitch, and measured yaw) during path execution, with the target yaw shown for comparison.}
\label{fig:auv_results}
\end{figure*}

BlueGros performed two autonomous inspection missions along the same desired path. Tracking is evaluated from arrival at the first target point until mission completion: $t=102.71$--$404.05$~s for the first execution and $t=433.35$--$725.55$~s for the second, using the experiment time axis.
Figure~\ref{fig:auv_results} presents the measured trajectories from both
executions together with the desired path and the vehicle orientation.
The desired path is defined by eight target points, numbered 1--8 in
Fig.~\ref{fig:auv_results}(a). This view shows the complete path-following
experiment and permits comparison of the orange desired path with the
measured trajectories over both executions. The trajectories reproduce the
successive inspection passes and the transitions between them, with visible
departures from the desired path segments and differences between the two runs,
particularly near some changes in direction.

The oblique three-dimensional view in Fig.~\ref{fig:auv_results}(b)
complements the first view by showing the spatial evolution of the measured
trajectories relative to the target points; the color scale indicates time.
Both runs follow the same sequence of target points and exhibit similar
overall path geometry. Table~\ref{tab:auv_tracking} quantifies the geometric path deviations
and attitude behavior of the two executions.

Figure~\ref{fig:auv_results}(c) shows the roll, pitch, and measured yaw
throughout the experiment, together with the target yaw. Roll and pitch remain
approximately around $0$~rad. Following an initial heading transient, yaw
remains generally close to the commanded orientation of
$\pi$~rad, with transient fluctuations during
execution. Angular deviations are evaluated with roll and pitch references of
$0$~rad and the illustrated yaw reference of $\pi$~rad, using wrapped
angular differences.

Tracking errors are evaluated from the estimated vehicle state on a 10-Hz time grid.  The desired path was adapted to the dimensions of the submerged tank net and comprises eight target points forming successive inspection passes at depths of 0.625, 1.5, 2.25, and 3.0~m. Path error is the distance to the current consecutive segment of this desired path, and depth error is measured relative to the commanded inspection depth. Angular errors use $e_{\psi}=\operatorname{atan2}(\sin(\psi-\psi_d),\cos(\psi-\psi_d))$, with the same wrapping convention for roll and pitch.

The path RMSE is 0.193~m and 0.199~m for the first and second executions, respectively, with p95 errors of 0.400~m and 0.402~m. Roll and pitch RMS errors remain below $1.2^{\circ}$ in both executions, while yaw RMSE is $8.61^{\circ}$ and $8.03^{\circ}$, including heading transients. Depth RMSE is 0.098~m and 0.097~m; maximum errors of approximately 0.82~m include transitions between inspection depths. Both missions completed all eight target points. The reference path totals 22.38~m between targets; estimated 3-D travel is 27.89~m in Run~1 and 28.77~m in Run~2. The two trials show comparable tracking performance under the tested conditions; additional trials are needed to assess statistical repeatability.
\begin{table}[!t]
\caption{Tank AUV tracking and attitude results. Path errors use the desired path; depth errors use commanded inspection depths. Travel sums estimated positions at 1~Hz from the first target to the last; Run~1 recording gaps are bridged linearly.}
\label{tab:auv_tracking}
\centering\footnotesize
\begin{tabular}{lrr}
\toprule
\textbf{Metric} & \textbf{Run 1} & \textbf{Run 2}\\
\midrule
Evaluation interval (s) & 102.71--404.05 & 433.35--725.55\\
Duration (s) & 301.33 & 292.20\\
Reference path length (m) & 22.38 & 22.38\\
Estimated traveled distance (m) & 27.89 & 28.77\\
Geometric path RMSE (m) & 0.193 & 0.199\\
Geometric path p95 (m) & 0.400 & 0.402\\
Geometric path maximum (m) & 0.495 & 0.429\\
Depth-command RMSE (m) & 0.098 & 0.097\\
Absolute depth p95 / max (m) & 0.042 / 0.813 & 0.044 / 0.817\\
Roll RMS ($^{\circ}$) & 1.11 & 1.10\\
Pitch RMS ($^{\circ}$) & 1.17 & 0.87\\
Yaw RMSE ($^{\circ}$) & 8.61 & 8.03\\
Absolute yaw p95 / max ($^{\circ}$) & 15.96 / 35.62 & 15.34 / 25.20\\
\bottomrule
\end{tabular}
\end{table}

\begin{figure*}[!t]
\centering
\includegraphics[width=\textwidth]{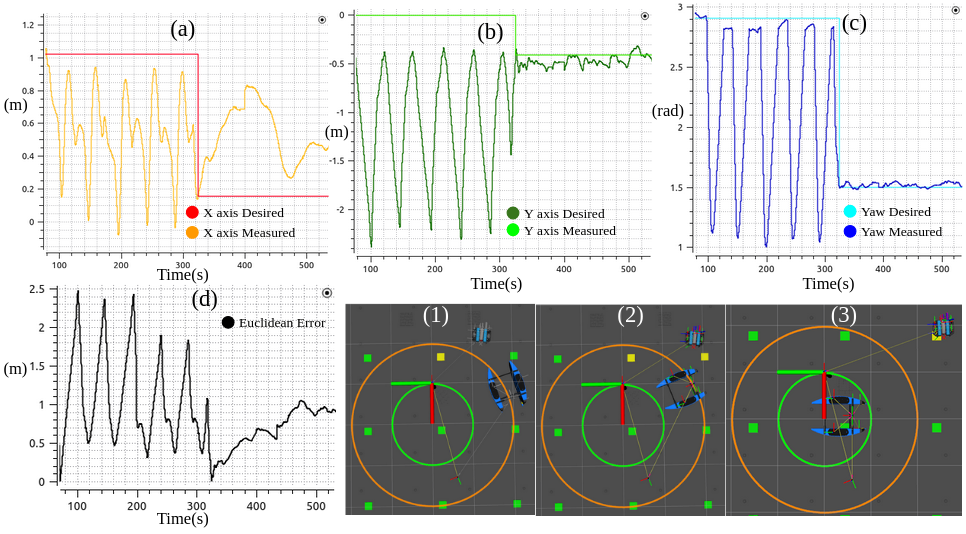}
\caption{ASV position-hold performance during the coordinated surface--underwater tank experiment: (a) desired and measured $X$ position; (b) desired and measured $Y$ position; (c) desired and measured yaw; and (d) Euclidean planar position error. Snapshots 1--3 illustrate displacement from the target region, reorientation toward the target, and return to the position-hold region, respectively.}
\label{fig:position_hold_usv}
\end{figure*}

The complementary surface behavior is presented in
Figure~\ref{fig:position_hold_usv}. Since the differential-thrust BlueBoat
actuates surge and yaw but cannot independently actuate sway, position holding
uses concentric thresholds around the desired planar position. The
position-hold configuration uses a 1-m arrival radius and a 2-m release
radius. After entering hold within 1~m, recovery is activated when the
vehicle moves beyond 2~m: the
ASV turns toward the target, advances toward it, and restores the desired
heading after returning to the acceptable region. The Position Hold
Controller supplies velocity references to the Body Velocity Controller,
with the Body Force Controller allocating the resulting force and moment to
the thrusters.

Figures~\ref{fig:position_hold_usv}(a) and (b) compare the desired and
measured $X$ and $Y$ positions, respectively, while
Fig.~\ref{fig:position_hold_usv}(c) compares desired and measured yaw.
The Euclidean planar position error in Fig.~\ref{fig:position_hold_usv}(d),
$e_{XY}(t)=\sqrt{[x_d(t)-x(t)]^2+[y_d(t)-y(t)]^2}$,
expresses displacement from the surface target. Comparing this displacement
with the arrival and release thresholds characterizes the controller's
hysteretic hold and recovery behavior. Snapshots
1--3 show representative stages of the maneuver: the vehicle is displaced
from the target region in snapshot~1, reorients toward the target in
snapshot~2, and returns within the region in snapshot~3 as position holding
and the desired heading are recovered. The circular regions in the snapshots
provide a spatial illustration of the position-hold behavior.

During approximately $t=100$--$310$~s, repeated drift and recovery cycles
are visible in the measured $X/Y$ responses and the planar error. The
temporary measured-yaw excursions in Fig.~\ref{fig:position_hold_usv}(c) accompany these maneuvers, whereas the desired yaw remains approximately constant within this interval. The tank filtration system was operating and produced a flow that pushed the ASV in the positive $Y$ direction. Since sway is not actuated, the vehicle drifts until it leaves the admissible region and then reorients and moves toward the target.

Table~\ref{tab:usv_hold} compares two position-hold periods, $t=72.59$--$312.76$~s and $t=325.65$--$536.63$~s, separated by a change in target position and heading. Position RMSE decreases from 1.374~m to 0.410~m, and yaw RMSE from $55.13^{\circ}$ to $1.59^{\circ}$. The first period includes five recovery maneuvers with a median duration of 12.60~s; its yaw error includes the heading changes required to return to the target. In the second period, all valid position estimates remain within the 1-m arrival radius and no recovery is needed.

At the second setpoint, the desired heading of $85.66^{\circ}$ is nearly aligned with the filtration flow in the positive $Y$ direction. Errors are evaluated from the estimated vehicle state.

\begin{table}[!t]
\caption{Tank ASV position-hold results for the two evaluated setpoints. HOLD denotes the mode active between arrival within 1~m and release beyond 2~m.}
\label{tab:usv_hold}
\centering\footnotesize
\begin{tabular}{lrr}
\toprule
\textbf{Metric} & \textbf{First setpoint} & \textbf{Second setpoint}\\
\midrule
Evaluation interval (s) & 72.59--312.76 & 325.65--536.63\\
Target $X,Y$ (m) & 1.020, -0.006 & 0.155, -0.415\\
Target yaw ($^{\circ}$) & 166.39 & 85.66\\
Planar position RMSE (m) & 1.374 & 0.410\\
Planar position p95 / max (m) & 2.320 / 2.488 & 0.665 / 0.681\\
Time within 1~m (\%) & 45.6 & 100.0\\
Time within 2~m (\%) & 85.4 & 100.0\\
Yaw RMSE, full interval ($^{\circ}$) & 55.13 & 1.59\\
Yaw RMSE, HOLD state ($^{\circ}$) & 42.40 & 1.59\\
Completed recovery episodes & 5 & 0\\
Median recovery time (s) & 12.60 & ---\\
\bottomrule
\end{tabular}
\end{table}

Together, the BlueGros path-following and BlueBoat position-hold results
demonstrate cooperative execution of complementary behaviors on heterogeneous
surface and underwater platforms within SURA. Maintaining the ASV in an
appropriate surface region supports the intended tether configuration while
the AUV executes its inspection path. Position holding is the surface
behavior selected for this experiment, with position holding on the ASV and trajectory following on the AUV. More tightly coordinated missions can be designed by composing the vehicle actions in behavior trees.

All reported tracking errors are evaluated using the filtered vehicle state. Surface localization uses LiDAR--inertial odometry, while underwater localization combines visual-marker observations with the onboard navigation measurements.
\subsection{Controller Runtime and Supervision}
Controller execution was profiled during the two AUV runs, the ASV position-hold periods, and the harbor survey (Table~\ref{tab:controller_runtime}). Updates run at approximately 200~Hz, corresponding to a 5-ms period. Mean execution times are computed from cumulative runtime counters, whereas percentiles and maxima use monitoring samples reported at approximately 1~Hz.

Individual-controller mean execution times range from 28.5 to 146.6~$\mu$s. The largest sampled p99 is 357.4~$\mu$s, approximately 7.1\% of the update period, and no execution-period exceedances occur in the evaluated counters. These results indicate available computation margin for the tested configurations, but do not establish worst-case timing or end-to-end sensing-to-actuation latency.
\begin{table*}[!t]
\caption{Controller execution profiling. Execution times are in microseconds ($\mu$s). Mean values use cumulative counters; percentiles and maxima use sampled update times.}
\label{tab:controller_runtime}
\centering\footnotesize
\begin{tabular}{llrrrrrr}
\toprule
\textbf{Scenario} & \textbf{Controller} & \textbf{Cycles} & \textbf{Mean ($\mu$s)} & \textbf{Median ($\mu$s)} & \textbf{p95 ($\mu$s)} & \textbf{p99 ($\mu$s)} & \textbf{Max. ($\mu$s)}\\
\midrule
Tank AUV & \emph{body\_force} & 119,997 & 138.9 & 136.0 & 149.0 & 156.0 & 172.0\\
Tank AUV & \emph{body\_velocity} & 119,998 & 28.5 & 25.0 & 40.0 & 47.0 & 52.0\\
Tank AUV & \emph{depth\_hold} & 119,197 & 83.9 & 83.0 & 100.0 & 111.0 & 121.0\\
Tank ASV & \emph{body\_force} & 89,998 & 146.6 & 139.0 & 190.4 & 357.4 & 421.0\\
Tank ASV & \emph{body\_velocity} & 88,598 & 43.0 & 41.0 & 52.0 & 144.1 & 178.0\\
Tank ASV & \emph{position\_hold} & 88,998 & 92.7 & 87.0 & 124.6 & 221.1 & 283.0\\
Harbor ASV & \emph{body\_force} & 95,198 & 139.5 & 140.0 & 172.2 & 184.2 & 192.0\\
Harbor ASV & \emph{body\_velocity} & 95,197 & 40.5 & 40.0 & 48.2 & 55.5 & 82.0\\
\bottomrule
\end{tabular}
\end{table*}

Table~\ref{tab:supervision} summarizes system supervision during the tank experiment. The AUV watchdog remains OK throughout, while the area monitor reports two warning episodes before path execution. The grouped AUV controller diagnostics report 723 OK and 16 WARN states. Timing warnings consider the margin between the accumulated maximum execution time and the reported update period. Controller monitoring, visual-marker localization, DVL altitude, and GPS diagnostics expose timing warnings or unavailable measurements; GPS is not used for underwater localization. The ASV navigation-frequency monitor reports 732 OK and 7 WARN states. These channels support fault identification alongside successful mission execution; controlled fault-injection experiments are still needed to evaluate detection and response latency.
\begin{table}[!t]
\caption{Tank supervision reports over the complete experiment. Counts denote reports rather than independent incidents; totals differ by monitor.}
\label{tab:supervision}
\centering\footnotesize
\begin{tabular}{lrrrr}
\toprule
\textbf{Monitor} & \textbf{OK} & \textbf{WARN} & \textbf{ERROR} & \textbf{STALE}\\
\midrule
AUV controllers & 723 & 16 & 0 & 0\\
AUV watchdog & 739 & 0 & 0 & 0\\
AUV navigation: depth & 739 & 0 & 0 & 0\\
AUV navigation: area & 696 & 43 & 0 & 0\\
AUV navigation: frequency & 739 & 0 & 0 & 0\\
Visual-marker pose & 707 & 5 & 2 & 19\\
DVL altitude & 506 & 0 & 226 & 0\\
GPS availability & 0 & 733 & 0 & 0\\
ASV navigator frequency & 732 & 7 & 0 & 0\\
\bottomrule
\end{tabular}
\end{table}

\section{Discussion}
The experiments illustrate the reuse of SURA components across heterogeneous platforms. The body-velocity and force-allocation controller structure, together with common action interfaces such as follow-path, supports both surface navigation and underwater inspection while retaining platform-specific control laws, sensing, and actuator configuration. Intervention extends these interfaces with manipulator and whole-body controllers rather than requiring a separate vehicle architecture.

The tank experiment demonstrates cooperative autonomous ASV and AUV operation on a shared network with compatible ROS~2 communication settings. The present deployment uses Cyclone DDS; discovery, network interfaces, and quality-of-service configuration require attention when several robots and high-bandwidth perception components operate together. Future development will explore separate DDS domains for control and perception, with explicit communication between them where needed, to reduce the discovery traffic reaching control components. Running SURA on Linux distributions configured for real-time operation is another direction to assess timing determinism beyond the observed controller execution margins.

Observability simplifies the identification and diagnosis of errors. Action feedback, estimated state, controller references and outputs, execution monitoring, and sensor diagnostics provide a trace from mission commands to vehicle behavior. The experiments show how these channels expose sensor availability and controller timing conditions, providing information for fault diagnosis and subsequent verification of corrective changes.

Planning and obstacle avoidance are necessary next steps toward greater autonomy. The current vehicle hardware interface targets the Blue Robotics Navigator, an expansion board for the Raspberry Pi~4~\cite{navigatorboard}. Developing a dedicated board for the Raspberry Pi~5 is a further direction to increase onboard computing resources while preserving SURA's higher-level interfaces. Additional trials with independent ground truth and controlled faults are also needed, and experimental validation of the intervention extension remains future work.
\section{Conclusion}
SURA provides a reusable ROS~2 architecture for autonomous surface and underwater robots, connecting mission execution, control, sensing, hardware interfaces, and supervision. The BlueBoat harbor survey demonstrates autonomous bathymetric mapping with a commercial robot and a low-cost multibeam sensor. The coordinated tank experiment combines BlueGros net inspection and underwater stereo mapping with BlueBoat position holding, demonstrating complementary autonomous tasks on heterogeneous platforms. Controller profiling and diagnostic feedback support the assessment of execution performance and system behavior during these missions. The manipulator interfaces and distributed payload deployment show how the architecture can be extended to intervention without redesigning the vehicle software chain. Future work will strengthen planning and obstacle avoidance, assess timing isolation, and experimentally validate manipulation tasks.
\section*{Acknowledgment}
This work was partially supported by grant PID2023-149910OB-C32, funded by MICIU/AEI/10.13039/501100011033 and by ERDF/EU, and by grant CIPROM/2023/47 (ARTEMISA), funded by the Generalitat Valenciana under the Prometeo programme for research groups of excellence.

The authors thank Alejandro Solis, laboratory technician, and Andrea Pino for their assistance with the mechatronic integration of the robots used in this work.

\begin{IEEEbiography}[{\includegraphics[width=1in,height=1.25in,clip,keepaspectratio]{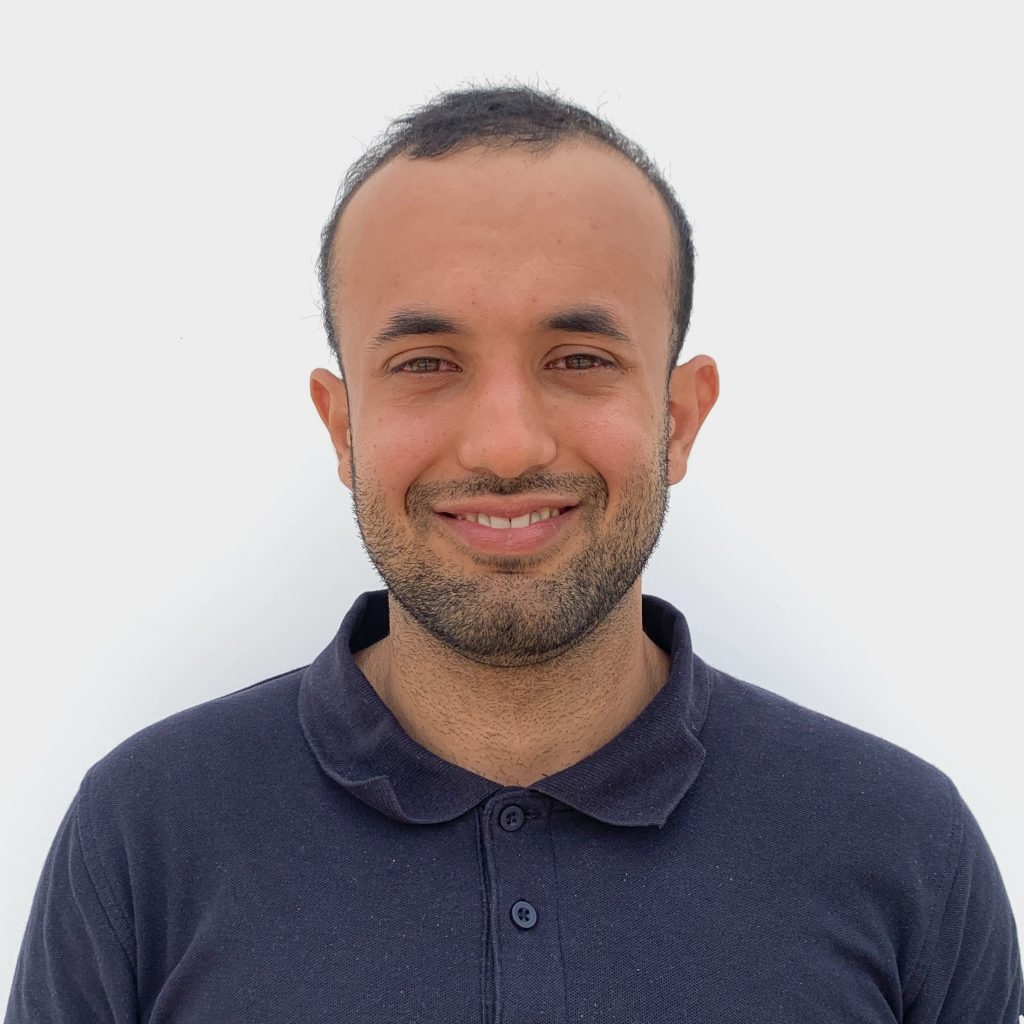}}]{Salvador López-Barajas} (b. 29 August 1998, Michoacán, México) received the B.S. degree in Mechatronics Engineering with honorable mention from the Instituto Tecnológico y de Estudios Superiores de Monterrey (ITESM), Mexico, in 2021, and the M.S. degree in Engineering Sciences from the same institution in 2023. His master’s research was carried out at the Research Centre for Robotics and Underwater Technologies (CIRTESU), Universitat Jaume I (UJI), Spain, where he worked on autonomous underwater inspection for aquaculture applications.

He is currently pursuing the Ph.D. degree at UJI, supported by an FPI doctoral fellowship from the Spanish Research Agency. His doctoral research focuses on autonomous inspection, maintenance, and repair (IMR) operations of underwater structures, with emphasis on underwater robotic intervention, manipulation, cooperative robotics, human–robot interaction, and control. He has contributed to research projects related to underwater robotics and autonomous systems, including THINKINAZUL (GVA-THINKINAZUL/2021/037, 2021-2025), COOPERAMOS (PID2020-115332RB-C32, 2021–2025), OPTIHROV (PDC2021-120791-C21, 2021-2024), EL-PEACETOLERO (H2020-EURATOM-1, ID: 945320, 2020–2025), and TANDEM/CARMEN (PID2023-149910OB-C31/C32, 2024–2027).

His research interests include underwater robotics, autonomous manipulation, intervention-AUV systems, cooperative multirobot systems, underwater communications, human–robot interfaces, AI-based perception, and robot control.
\end{IEEEbiography}

\begin{IEEEbiography}[{\includegraphics[width=1in,height=1.25in,clip,keepaspectratio]{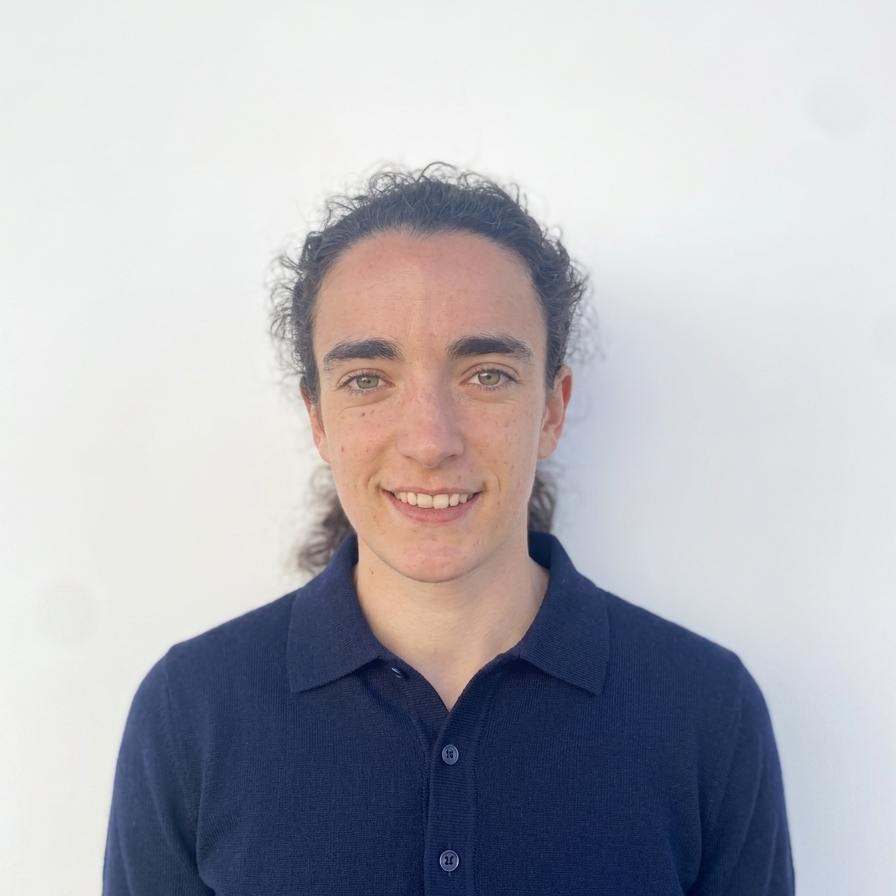}}]{Inés Pérez Edo}
received the B.Sc. degree in Robotic Intelligence in 2025 and the M.Sc. degree in Intelligent Systems in 2026, both from Universitat Jaume I (UJI), Castellón de la Plana, Spain.

In 2025, she joined the Research Centre for Robotics and Underwater Technologies (CIRTESU) at UJI through a curricular internship and a research initiation scholarship, where she worked on perception and autonomous manipulation for underwater robotic systems. Since January 2026, she has been working as a Software Technician at CIRTESU within the European TANDEM project, contributing to the development and integration of robotic software, perception, and control for cooperative marine robotic systems. Her research work has contributed to publications in underwater robotics and autonomous object recovery.

Her research interests include underwater robotics, computer vision, deep learning, autonomous robotic manipulation, cooperative robotics, and intelligent systems.
\end{IEEEbiography}

\begin{IEEEbiography}[{\includegraphics[width=1in,height=1.25in,clip,keepaspectratio]{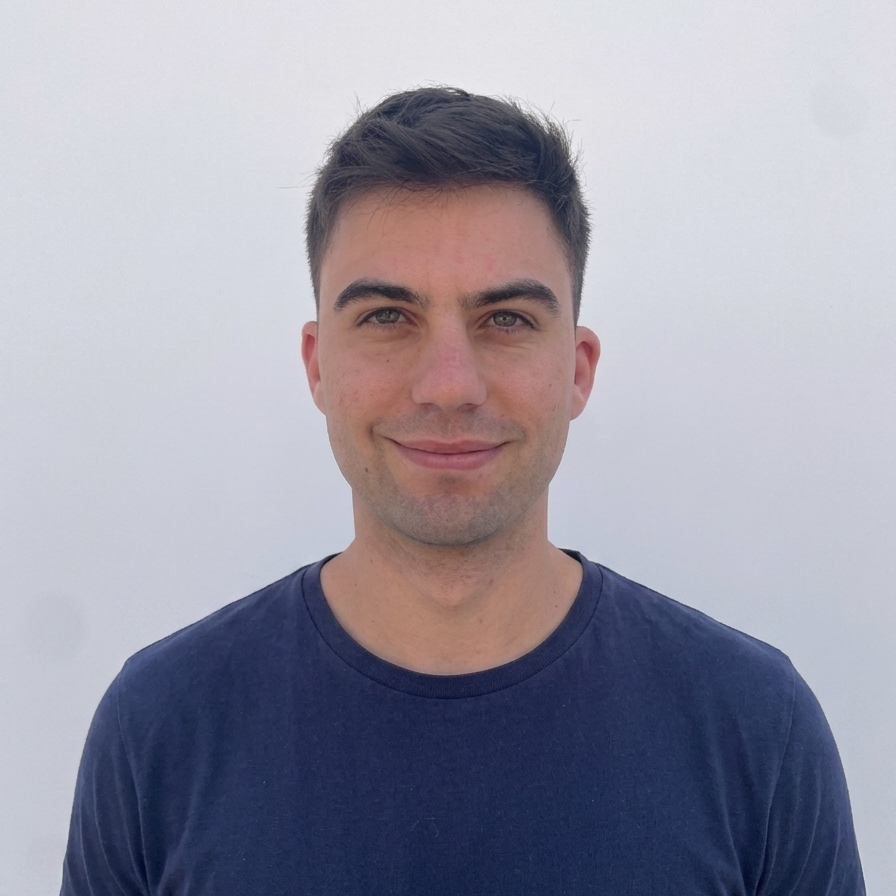}}]{Mario López Honrubia}
was born in La Vall d'Uixó, Castellón, Spain, in March 2004. He received the B.Sc. degree in robotic intelligence from the Universitat Jaume I (UJI), Castelló de la Plana, Spain, in 2026. He is currently pursuing the Erasmus Mundus Joint Master's degree in Intelligent Field Robotic Systems (IFRoS) with the University of Girona, Spain.

In 2025, he was a Robotics Software Development Intern with ARTI -- Autonomous Robot Technology GmbH, Graz, Austria, where he contributed to the migration of mobile robotic systems from ROS 1 to ROS 2. In 2026, he was a Research Intern with the Interaction and Robotic Systems Laboratory (IRS-Laboratory) at the Research Centre for Robotics and Underwater Technologies (CIRTESU), UJI, where he carried out research on autonomous surface and underwater robotics. There, within the framework of the TANDEM project (PID2023-149910OB-C32), he developed his bachelor's thesis, ``LiDAR--Inertial SLAM and ROS 2 Control Integration for an Unmanned Surface Vehicle.'' He is a co-author of an IEEE ICRA 2026 workshop contribution on underwater manipulation, and he delivered a workshop on real-time ROS 2 control for marine robotics at ROSCon Spain 2026. His research interests include marine and underwater robotics, autonomous systems, robot control, and learning-based control.
\end{IEEEbiography}

\begin{IEEEbiography}[{\includegraphics[width=1in,height=1.25in,clip,keepaspectratio]{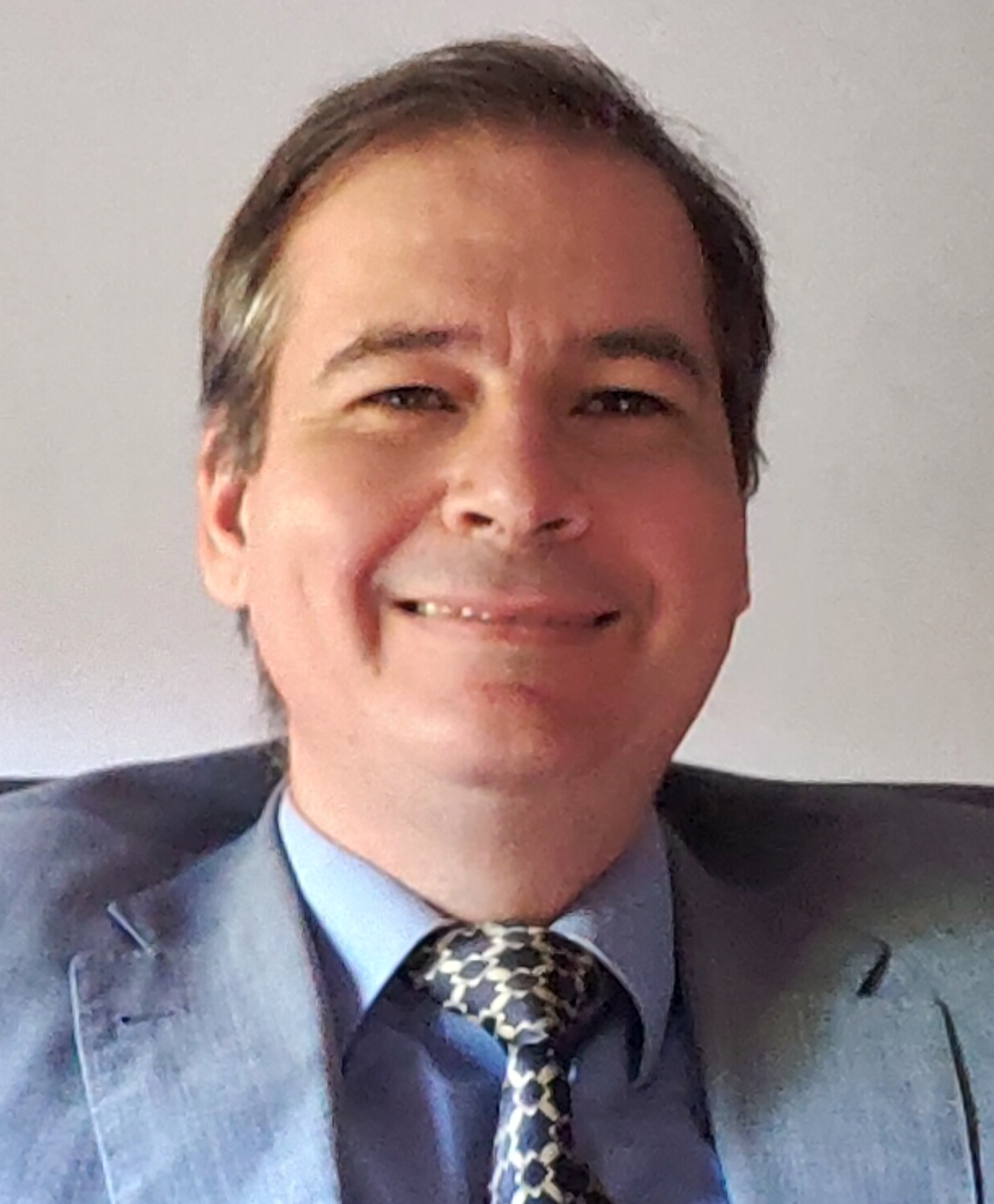}}]{Raúl Marín} (IEEE Senior Member) received the B.Sc. degree in computer science engineering and the Ph.D. degree in engineering from the Jaume I University of Castellon, Spain, in 1996 and 2002, respectively. The subject of his Ph.D. was the development of a supervisory controlled telerobotic system via web, by using object and speech recognition, 3D virtual environments, grasping determination, and augmented reality. In 1996, he worked with Nottingham University Science Park, U.K., studying multimedia and simulation techniques for human–computer interfaces. In 1997, he joined Lucent Technologies (Bell Labs Innovations Research and Development) and worked as a Researcher, a Software Developer, and a Software Architect at the Switching and Access Division. In 1999, he began to teach and research as a Professor at the Jaume I University of Castellon. Since 2009, he has been working as an Associate Professor at the Department of Computer Science, Jaume I University of Castellon, where he lectures computer networking, and robotics. He has been appointed as a Visiting Scientist at Blaise Pascal University, in 2002, the University Polithecnique of Madrid, in 2007, the University Federal of Brasilia, in 2016, and European Organization for Nuclear Research (CERN) (2015, 2018-2026), studying new techniques for telemanipulation in hazardous environments. He has teaching experience in computer science engineering degree, the intelligent systems master, the EU EMARO advanced robotics master, and the EU MIR Marine/Maritime Intelligent Robotics Master, among others. He has participated in research projects, such as FP6 GUARDIANS (group of unmanned assistant robots deployed in aggregative navigation supported by scent detection), FP7 TRIDENT Project (marine robots and dexterous manipulation for enabling autonomous underwater multipurpose intervention missions), and H2020 El-Peacetolero (embedded electronic solutions for polymer innovative scanning tools using light emitting devices for diagnostic routines). His research interests include robotics and rescue and underwater, including subjects such as localization, networks of sensors and actuators, object recognition, telerobotics, and education. He is the author or coauthor of around 150 research publications on these subjects.
\end{IEEEbiography}

\begin{IEEEbiography}[{\includegraphics[width=1in,height=1.25in,clip,keepaspectratio]{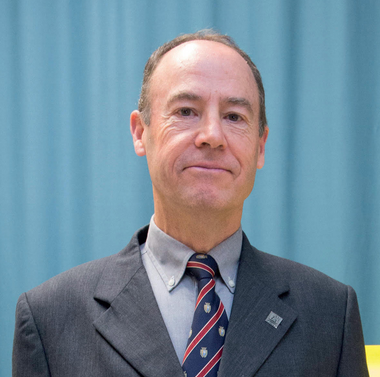}}]{Pedro J. Sanz} (Senior Member, IEEE) is Full Professor in the Computer Science and Engineering Department at Universitat Jaume I (UJI, Spain), and head of CIRTESU (Research Centre for Robotics and Underwater Technologies). He holds a B.Sc. in Physics by the University of Valencia (UV), M.Sc in Engineering (CAD/CAM) from the Technical University of Valencia (UPV) and a Ph.D. in Computer Engineering by UJI. Sanz has
been appointed as Visiting Scientist at different Universities, like TUM (GERMANY, 2000 and 2016), Blaise Pascal (FRANCE, 2002), Bologna (ITALY, 2008). He was a Member of the Advisory Committee of the IEEE Systems Council (2008-12) and the Humanoids Competition Chair during “2014 IEEE-RAS International Conference on Humanoid Robots” (Madrid, 2014). Chair of several Tutorials and Workshops within outstanding International Conferences on Robotics (IROS, IFAC, ICMA). Sanz has served as Associate Editor of some outstanding Journals (IEEE RAM, IEEE SMC Part C). He has been the Coordinator of the Spanish Robotics Network (CEAIFAC, 2012-16), and his main research interests are devoted to Multisensory based Grasping and Dexterous Manipulation, Telerobotics and Human-Robot Interaction (HRI), all of them applied to real life scenarios, including assistive and underwater robotics.
Further details: https://sciprofiles.com/profile/sanzp
\end{IEEEbiography}
\end{document}